\documentclass[letterpaper,10pt,conference]{ieeeconf}
\IEEEoverridecommandlockouts
\usepackage[utf8]{inputenc}
\usepackage[T1]{fontenc}
\usepackage{graphicx}
\usepackage{amsmath,amssymb}
\usepackage[dvipsnames]{xcolor}
\usepackage{booktabs}
\usepackage{multirow}
\usepackage{longtable}
\usepackage{wrapfig}
\usepackage{tabularx}
\usepackage{float}
\let\labelindent\relax
\usepackage[shortlabels,inline]{enumitem}
\usepackage{cite}
\usepackage[hyphens]{url}

\usepackage[breaklinks,hidelinks]{hyperref}
\usepackage[capitalize]{cleveref}
\crefname{section}{Sec.}{Secs.}
\Crefname{section}{Section}{Sections}
\crefname{table}{Tab.}{Tabs.}
\Crefname{table}{Table}{Tables}

\makeatletter
\let\SSGraphOriginalMakeCaption\@makecaption
\renewcommand{\fnum@table}{Table~\thetable}
\long\def\@makecaption#1#2{%
  \ifx\@captype\@IEEEtablestring
    \begingroup
      \normalfont\footnotesize
      \setbox\@tempboxa\hbox{#1.~~ #2}%
      \ifdim\wd\@tempboxa>\hsize
        \setbox\@tempboxa\hbox{#1.~~ }%
        \parbox[t]{\hsize}{%
          \normalfont\footnotesize
          \noindent\unhbox\@tempboxa#2}%
      \else
        \ifcenterfigcaptions
          \hbox to\hsize{\hfil\box\@tempboxa\hfil}%
        \else
          \hbox to\hsize{\box\@tempboxa\hfil}%
        \fi
      \fi
      \par
    \endgroup
    \@IEEEtablecaptionsepspace
  \else
    \SSGraphOriginalMakeCaption{#1}{#2}%
  \fi
}
\makeatother

\let\SSGraphOriginalSection\section
\RenewDocumentCommand{\section}{s o m}{%
  \IfBooleanTF{#1}{%
    \SSGraphOriginalSection*{\MakeUppercase{#3}}%
  }{%
    \IfNoValueTF{#2}{%
      \SSGraphOriginalSection[#3]{\MakeUppercase{#3}}%
    }{%
      \SSGraphOriginalSection[#2]{\MakeUppercase{#3}}%
    }%
  }%
}

\title{\LARGE\bf SSGraph: Learning Visually Grounded Scene Graphs for Surgical Understanding}

\author{Yiguo~Fan$^{1, *}$, Chen~Zhang$^{2, *}$, Tianqi~Yang$^{1}$, Yunxi~Tang$^{1, 4}$, Yusuke~Iwasawa$^{3}$,\\
Yutaka~Matsuo$^{3}$, Qian~Niu$^{3, \dagger}$, Kwok~Wai~Samuel~Au$^{1, 4, \dagger}$, and Xiangyu~Chu$^{1, 4, \dagger}$\\
{\small
$^{1}$The Chinese University of Hong Kong\quad
$^{2}$Xiamen University\quad
$^{3}$The University of Tokyo\quad
$^{4}$The Multi-Scale Medical Robotics Center
}
\thanks{
$^{*}$ Equal Contribution.
$^{\dagger}$ Equal Corresponding Author. (\url{qian.niu@weblab.t.u-tokyo.ac.jp, {samuelau, xiangyuchu}@cuhk.edu.hk})
}
}

\makeatletter
\IEEEaftertitletext{%
  \vspace{-0.4em}%
\begin{minipage}{\textwidth}
    \centering
    \includegraphics[width=\textwidth]{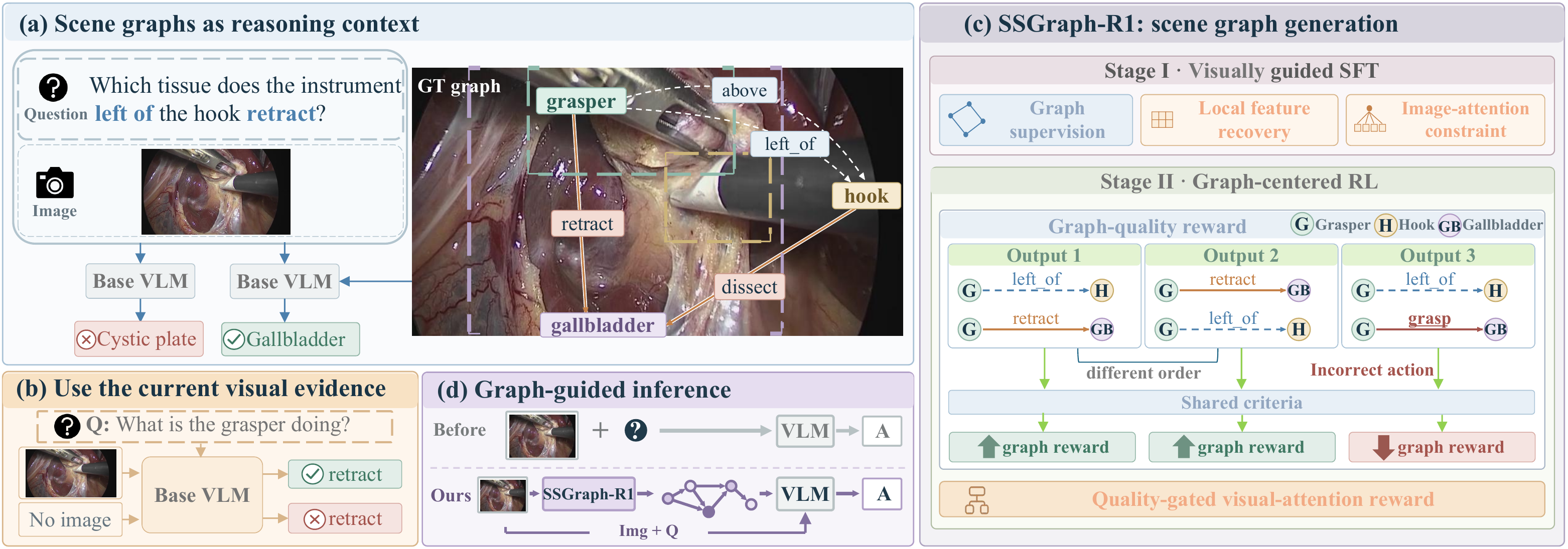}
    \def\@captype{figure}%
    \caption{
        \textbf{Motivation and overview of SSGraph.}
(a) A ground-truth scene graph helps the same base VLM answer a question requiring spatial and action reasoning.
(b) The base VLM can also predict the correct action without the image, highlighting that answer correctness alone does not establish visual grounding.
These observations motivate (c) SSGraph-R1, which learns to generate scene graphs grounded in current visual evidence.
(d) The resulting graphs serve as structured context, enabling graph-guided surgical reasoning.
    }
    \label{fig:teaser}
\end{minipage}\vspace{0.6em}}
\makeatother

\begin{document}
\maketitle
\thispagestyle{empty}
\pagestyle{empty}

\begin{abstract}
Surgical scene understanding requires identifying interactions and spatial relations among instruments and anatomical structures. 
Scene graphs encode these relationships, but instrument–anatomy combinations alone do not determine current actions, making visual grounding essential for relation prediction.
We introduce SSGraph, an instrument-centered scene graph representation that organizes localized entities around surgical instruments and explicitly encodes their action and spatial relations.
Building on this representation, we develop SSGraph-R1, an 8B vision–language model for visually grounded surgical scene graph generation.
In Stage I, Visually Grounded Supervised Fine-Tuning augments graph supervision with local feature recovery and an image-attention constraint to encourage relation predictions grounded in current visual evidence.
Stage II, Graph-Centered Reinforcement Learning, uses GRPO with a graph-quality reward to address the mismatch between token-level supervision and graph-level evaluation, while a quality-gated visual-attention reward maintains visual guidance.
We curate SSGraph-Scenes, a laparoscopic cholecystectomy image–graph dataset for graph generation, and introduce SSGraph-Bench, a multitask visual question-answering benchmark for downstream understanding.
With generated graphs as context, our approach achieves 70.20\% average accuracy across the seven task families in SSGraph-Bench, exceeding its backbone and GPT-6 Astra by 17.93 and 11.35 percentage points, respectively.
\end{abstract}    
\section{Introduction}
Autonomy in laparoscopic surgery requires identifying instruments and anatomy, understanding their relationships, and interpreting scenes under surgical protocols and safety constraints ~\cite{kim2025srt, long2025surgical}.
Scene graphs connect entities and relations into explicit context for reasoning, supporting surgical action recognition and critical view of safety assessment ~\cite{shin2025holisticsurgicalscenegraph, murali2023latentgraphrepresentationscritical}.
Beyond surgery, 3D scene graphs support robotic planning~\cite{ gu2024conceptgraphs}, while trajectory representations enable policy learning with limited action-labeled data~\cite{ wen2024anypointtrajectorymodelingpolicy}.
These examples motivate investigating whether a shared surgical scene representation can provide reusable context across tasks, particularly where privacy limits data access and expert annotation is costly.

Realizing this potential requires addressing two connected challenges: how to construct useful and accurate graph context, and how to ground relation predictions in the current image.
Surgical approaches range from instrument–action–target triplets~\cite{sharma2023surgicalactiontripletdetection, li2024parameter} to richer graphs with spatial relations and operating-hand information~\cite{murali2023latentgraphrepresentationscritical, 
shin2025holisticsurgicalscenegraph}.
Figure \ref{fig:teaser} (a) illustrates why representation matters: answering the question requires locating the instrument to the left of the hook before identifying its retraction target.
This spatial link is absent from the action triplet, motivating a careful choice of relations for reasoning context and a model that generates them accurately.
%
The second challenge concerns the visual evidence used to predict these relations. 
Instrument knowledge graphs and knowledge-guided reasoning provide useful surgical priors~\cite{Low_2026, 10886944}, but recurring instrument–anatomy pairings can correspond to different actions, making current visual evidence necessary to identify the interaction occurring in a particular frame.
SurgCheck~\cite{shin2026surgcheckvisionlanguagemodelsreally} reports that surgical VQA models can rely on entity names even when visual grounding cues are available.
These observations motivate strengthening the use of current visual evidence in graph relation prediction while retaining useful surgical priors (Figure \ref{fig:teaser} (b)).

\begin{figure*}[!t]
    \centering
    \includegraphics[width=\linewidth]{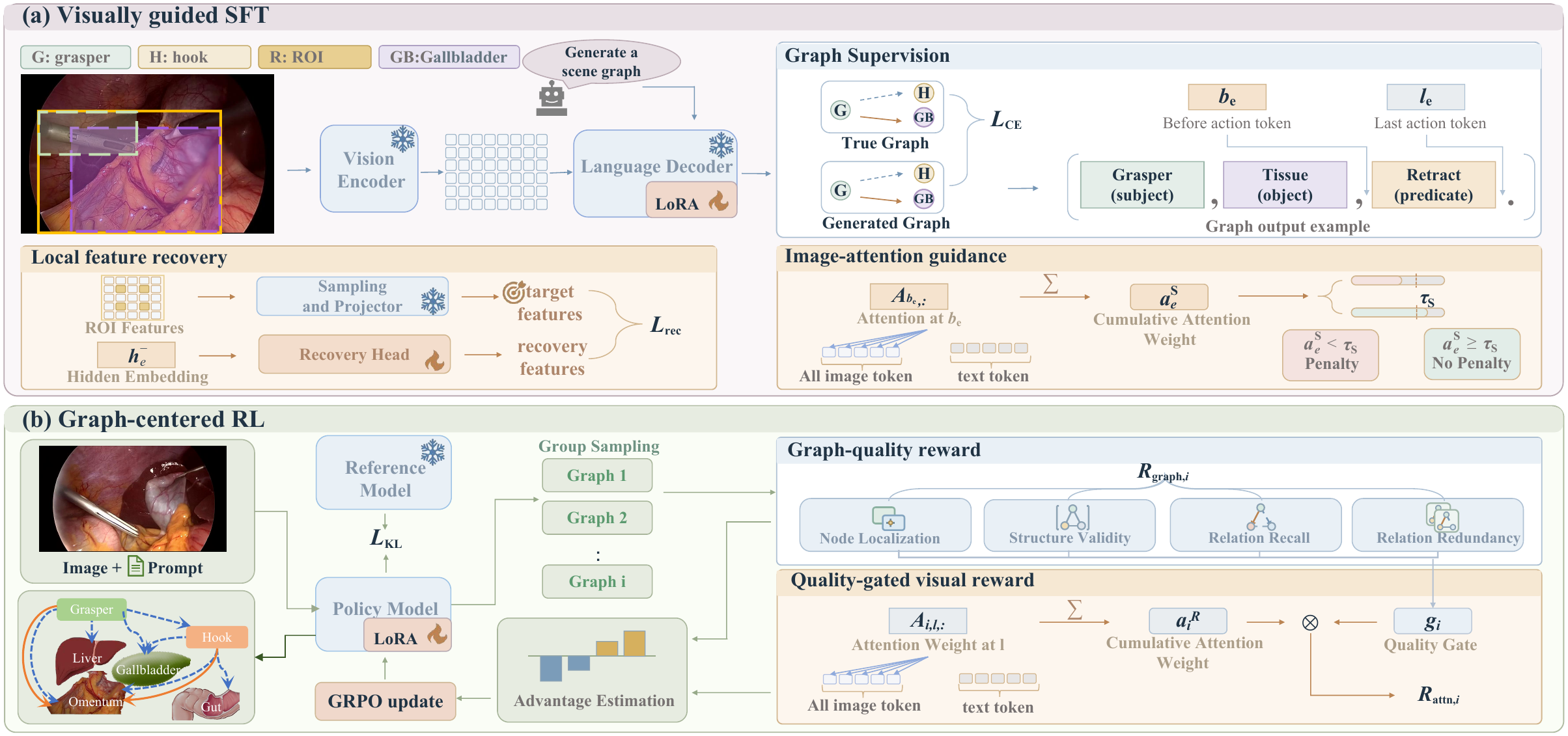}
    \caption{
\textbf{Pipeline of SSGraph-R1.}
Given a surgical image, SSGraph-R1 generates an SSGraph with localized entities and action and spatial relations.
\textbf{(a) Visually grounded SFT.}
Graph sequence supervision is augmented with two visual objectives.
Local feature recovery reconstructs frozen features of instrument--target regions from pre-predicate decoder states, encouraging retention of local visual evidence.
Image-attention guidance penalizes insufficient attention to image tokens.
\textbf{(b) Graph-centered RL.}
GRPO optimizes node localization, structural validity, and relation coverage while penalizing duplicate relations.
An additional visual-attention reward is computed at the last predicate token of correctly matched action edges and gated by graph quality.
}
    \label{fig:method}
\end{figure*}

To address these challenges, we introduce \textbf{SSGraph}, an instrument-centered scene graph representation that integrates localized entities with action and spatial relations.
Since instruments carry out surgical manipulations, SSGraph organizes relations around them, connecting their actions and targets with their spatial context.
Our 8B vision–language model, \textbf{SSGraph-R1}, generates these graphs through two stages with visual guidance (Figure \ref{fig:method}).
Stage I, \textbf{Visually Grounded Supervised Fine-Tuning}, combines complete-graph supervision with local feature recovery and an image-attention constraint to strengthen the visual basis of action prediction.
Because token-level sequence fitting does not directly optimize graph-level correctness, in Stage II, we further train the supervised model with \textbf{Graph-Centered Reinforcement Learning}, following prior work on reinforcement learning for scene graph generation~\cite{chen2025compilescenegraphsreinforcement}.
Using GRPO~\cite{shao2024deepseekmath}, we optimize a graph-quality reward that evaluates node localization, structural validity, relation coverage and relation redundancy.
A quality-gated visual-attention reward maintains visual guidance by rewarding image attention for correctly predicted actions only when graph-quality criteria are met.
At inference, the generated graph is provided alongside the original image as relational context for downstream question answering (Figure \ref{fig:teaser} (d)).

We curate \textbf{SSGraph-Scenes}, an image–graph dataset built from CholecT45~\cite{nwoye2022rendezvous} and complementary annotations, for learning graph generation, and \textbf{SSGraph-Bench}, a visual question-answering benchmark covering seven task families, for downstream evaluation.
%
With generated graphs as context, our approach achieves 70.20$\%$ family-macro accuracy on SSGraph-Bench, exceeding its backbone, the strongest evaluated surgical-domain baseline, and GPT-6 Astra by 17.93, 13.19, and 11.35 percentage points, respectively.
%
Graph-generation results and ablations support our training design, graph-context comparisons support the representation’s utility, and region-masking analyses provide behavioral evidence of visual grounding.
Our main contributions are threefold:



\begin{itemize}[
    labelindent=0pt,
    leftmargin=*,
    itemsep=3pt,
    topsep=4pt,
    parsep=0pt
]
\item We introduce \textbf{SSGraph}, an instrument-centered representation linking localized entities through action and spatial relations.
\item We develop \textbf{SSGraph-R1}, an 8B model combining graph-quality optimization with visual guidance throughout supervised and reinforcement learning.
\item We curate \textbf{SSGraph-Scenes} for learning surgical scene graph generation and introduce \textbf{SSGraph-Bench} for evaluating downstream understanding through multitask visual question answering.
\end{itemize}

\section{Related Works}
\textbf{Scene Graphs for Surgical Scene Understanding.}
Surgical scene graphs have supported report generation~\cite{lin2022sgt}, operating-room modeling~\cite{ozsoy2024oracle}, and safety assessment~\cite{murali2023latentgraphrepresentationscritical}.
Early methods learned tool–tissue interaction graphs with dedicated visual and graph networks (~\cite{islam2020learningreasoninggraphstructure, Murali_2023}).
Recent works (~\cite{ozsoy2025mmorlargemultimodaloperating, ozsoy2025specializedfoundationmodelsintelligent}) use Multimodal Large Language Models to improve scene graph generation. 
However, learning to reproduce a reference serialization does not directly optimize the correctness of a scene graph well.
We introduce SSGraph-R1 which combines supervised fine-tuning with attention-guided, graph-centric reinforcement learning.
It generates surgical scene graphs more reliably and accurately.

\textbf{Vision–Language Models for Surgical Understanding.} 
Surgical vision--language models address visual question answering and localized answering~\cite{seenivasan2022surgicalvqavisualquestionanswering,bai2023surgical},
grounded dialogue and video understanding~\cite{li2024llavasurgmultimodalsurgicalassistant,wang2026endochat},
and broader multitask understanding~\cite{zeng2025surgvlmlargevisionlanguagemodel,ozsoy2025specializedfoundationmodelsintelligent}.
%

Knowledge-guided approaches incorporate instrument knowledge and procedural context~\cite{10886944,Low_2026}.
SurgCheck~\cite{shin2026surgcheckvisionlanguagemodelsreally} diagnoses reliance on question wording, while Sureon~\cite{perez2026sureonbenchmarkvisionlanguagemodelsurgical} curates questions to require visual evidence.
%
These studies motivate our focus on visual grounding, which we address during scene graph learning to provide relational context for downstream understanding.

\section{Method}


Our goal is to improve models' understanding of surgical images to support surgical autonomy.
We formulate this as surgical scene graph generation,
using the graph as an intermediate representation to highlight key entities and relations for downstream reasoning.
To generate more accurate scene graphs grounded in the current surgical scenes and provide richer structured information for downstream tasks,
we introduce
\textbf{SSGraph-R1}.
As shown in Figure~\ref{fig:method}, the supervised
fine-tuning (SFT) stage supplements graph supervision with local feature
recovery and image-attention guidance.
The reinforcement learning (RL) stage further optimizes graph quality while encouraging attention to the current image.

\subsection{Problem Formulation}
Given an endoscopic image \(I\), we generate a surgical scene graph
\(\mathcal{G}=(\mathcal{V},\mathcal{E}_{\mathrm{sp}},\mathcal{E}_{\mathrm{act}})\),
where each node \(v\in\mathcal{V}\) represents an instrument or anatomical structure and is characterized by its category and bounding box when available.
All edges are directed.
Action edges \(\mathcal{E}_{\mathrm{act}}\)
specify the current instrument interactions,
while spatial edges \(\mathcal{E}_{\mathrm{sp}}\) encode the relative positions of these entities.

\subsection{Training Paradigm}

\subsubsection{Data Rearrangement}
We use laparoscopic cholecystectomy as a testbed for our method. 
Building on annotations from CholecT45~\cite{nwoye2022rendezvous} and subsequent studies, we curate \textbf{SSGraph-Scenes} with 88,644 image--graph pairs.
Its instrument-centered graphs retain all annotated actions alongside instrument--anatomy and instrument--instrument spatial relations.
We standardize spatial predicate directions and remove ambiguous or geometrically unsupported containment relations.
For training and evaluation, we adopt a video-disjoint split of the 45 source videos: 31 for training, 5 for validation, and 9 for testing.

\subsubsection{Visually Grounded Supervised Fine-Tuning}
We first fine-tune Qwen3-VL-8B-Instruct on the training split of SSGraph-Scenes to generate instrument-centered scene graphs from surgical images.
Each training example consists of a surgical image $I$, a graph-generation instruction $q$, and an annotated target graph.
The graph specifies instrument and anatomical entities, their bounding boxes, and action and spatial relations between entities.
We serialize this graph into a target token sequence $y^*=(y_1^*,\ldots,y_T^*)$, where $T$ is the sequence length.
Relations are serialized in subject--object--predicate order.
The vision encoder remains frozen, while the language decoder is adapted with LoRA.


For each example, the basic graph-generation objective is the token-averaged cross-entropy loss:
\begin{equation}
\mathcal{L}_{\mathrm{CE}}
= -\frac{1}{T}\sum_{t=1}^{T}
\log \pi_{\theta}\bigl(y_t^* \mid I,q,y_{<t}^*\bigr),
\label{eq:SSGraph-R1_ce}
\end{equation}
where $\pi_{\theta}$ denotes the adapted model's conditional token distribution and $y_{<t}^*$ is the ground-truth graph prefix.
This objective teaches the model the graph output format and the basic semantics of surgical entities and relations.
It provides a foundation for grounding graph generation in image evidence.

\noindent\textbf{Feature recovery.}
VLMs may hallucinate surgical interactions when they overrely on semantic priors without sufficient grounding in the current image. 
We therefore introduce our feature recovery mechanism that reconstructs visual features of key interaction regions from the prediction states of selected action relations. 
This encourages the model to retain patient-specific visual evidence and produce action and target predictions that are more faithful to the current surgical scene.


Let $\mathcal{A}^*\subseteq\mathcal{E}_{\mathrm{act}}^*$ contain non-null action edges with an instrument subject, unambiguous endpoints, and valid endpoint bounding boxes.
For each edge $e$ in a sampled subset $\mathcal{S}\subseteq\mathcal{A}^*$ of at most two edges per image,
we extract a visual target $\mathbf{V}_e^*$ from frozen features within the smallest rectangle $U_e$ enclosing its subject and object boxes.
We bilinearly sample and apply a fixed projection to obtain target features.
Let $b_e$ and $l_e$ denote the positions immediately before and at the end of the predicate field.
We extract the final decoder state $\mathbf{h}_e^{-}$ at $b_e$ and train a small head $D_{\phi}$ to recover the target:
\begin{equation}
\mathcal{L}_{\mathrm{rec}}
= \frac{1}{|\mathcal{S}|}\sum_{e\in\mathcal{S}}
d_{\mathrm{cos}}\!\left(D_{\phi}(\mathbf{h}_e^{-}),\mathbf{V}_e^*\right),
\label{eq:SSGraph-R1_recovery}
\end{equation}
where $d_{\mathrm{cos}}$ is the mean cosine distance.

\noindent\textbf{Maintaining visual attention.}


We add a differentiable attention objective at the pre-predicate positions to encourage direct access to visual evidence during relation prediction.
For each selected action edge $e\in\mathcal{S}$, we sum the attention probabilities from position $b_e$ to all image tokens and average across all heads in four decoder layers, spanning the decoder depth.
This image-attention share, $a_e^{\mathrm{S}}$, measures the proportion of attention assigned to the image, with probabilities normalized over all causally available non-padding tokens, including text tokens.
We impose a minimum-attention penalty:
\begin{equation}
\mathcal{L}_{\mathrm{attn}}
= \frac{1}{|\mathcal{S}|}\sum_{e\in\mathcal{S}}
\max\!\left(0,1-\frac{a_e^{\mathrm{S}}}{\tau_{\mathrm{S}}}\right),
\qquad \tau_{\mathrm{S}}=0.1.
\label{eq:SSGraph-R1_attention}
\end{equation}
Here, $\tau_{\mathrm{S}}$ specifies a target minimum image-attention share of 10\%, averaged over the selected layers and heads.
The penalty vanishes once this threshold is reached.


The resulting SFT objective is
\begin{equation}
\mathcal{L}_{\mathrm{SFT}}
= \mathcal{L}_{\mathrm{CE}}
+ \lambda_{\mathrm{rec}}\mathcal{L}_{\mathrm{rec}}
+ \lambda_{\mathrm{attn}}\mathcal{L}_{\mathrm{attn}}.
\end{equation}
Both auxiliary losses backpropagate into the decoder LoRA adapters, encouraging local visual information retention and attention to the current image.

\subsubsection{Graph-Centered Reinforcement Learning}

SFT learns to reproduce annotated graph sequences through token-level supervision, but does not directly optimize graph-level correctness.
GRPO complements SFT by comparing $K$ graphs sampled for the same image and instruction and favoring candidates with better node localization and relation coverage.

For a valid prediction \(\hat{\mathcal{G}}_i\) and its target \(\mathcal{G}^*\), we define
\begin{equation}
\begin{aligned}
R_{\mathrm{graph},i}
&= w_{\mathrm{N}}R_{\mathrm{nodes},i}
 + w_{\mathrm{E}}R_{\mathrm{edges},i} \\
&\quad + w_{\mathrm{F}}R_{\mathrm{format},i}
 - \gamma_{\mathrm{D}}R_{\mathrm{dup},i},
\end{aligned}
\label{eq:SSGraph-R1_graph_reward}
\end{equation}
where \(w_{\mathrm{N}}=0.2\), \(w_{\mathrm{E}}=0.7\),
\(w_{\mathrm{F}}=0.1\), and \(\gamma_{\mathrm{D}}=0.05\).




\begin{itemize}
    \setlength{\itemsep}{2pt}
    \setlength{\parskip}{0pt}
    \setlength{\parsep}{0pt}

    \item \textbf{Node quality:}
    $R_{\mathrm{nodes},i}$ combines annotated-node recall and
    box IoU under category-consistent one-to-one matching.
    The IoU sum is normalized by the number of target boxes;
    when none are available, only recall is used.

    \item \textbf{Relation coverage:}
    $R_{\mathrm{edges},i}$ is a weighted average of recall over
    annotated action and spatial groups, requiring matching
    predicates and aligned endpoints.
    No additional false-positive penalty is applied.

    \item \textbf{Format validity:}
    $R_{\mathrm{format},i}=1$ for valid, internally
    consistent graphs.
    Invalid graphs receive $R_{\mathrm{graph},i}=-1$.

    \item \textbf{Duplicate penalty:}
    $R_{\mathrm{dup},i}$ is the fraction of repeated relation
    entries, which are removed before computing relation recall.

\end{itemize}

\noindent\textbf{Quality-gated visual attention.}
To maintain attention to the current image during RL, we supplement graph correctness rewards with a visual-attention reward.
Let $\mathcal{A}_{\mathrm{R}}^*$ contain eligible reference actions for RL and $\mathcal{M}_i$ their unique, strictly matched predictions.
For each matched edge $\hat e$, we measure visual attention $a_{i,\hat e}^{\mathrm{R}}$ at the last token of its serialized predicate field in candidate $i$, denoted by $l_{i,\hat e}$.
Attention is again aggregated over all image tokens, selected layers, and heads.
The gate $g_i$ is one only for valid graphs whose node quality and annotated relation-group recall meet fixed thresholds.

\begin{figure*}[!t]
    \centering
    \includegraphics[width=\linewidth]{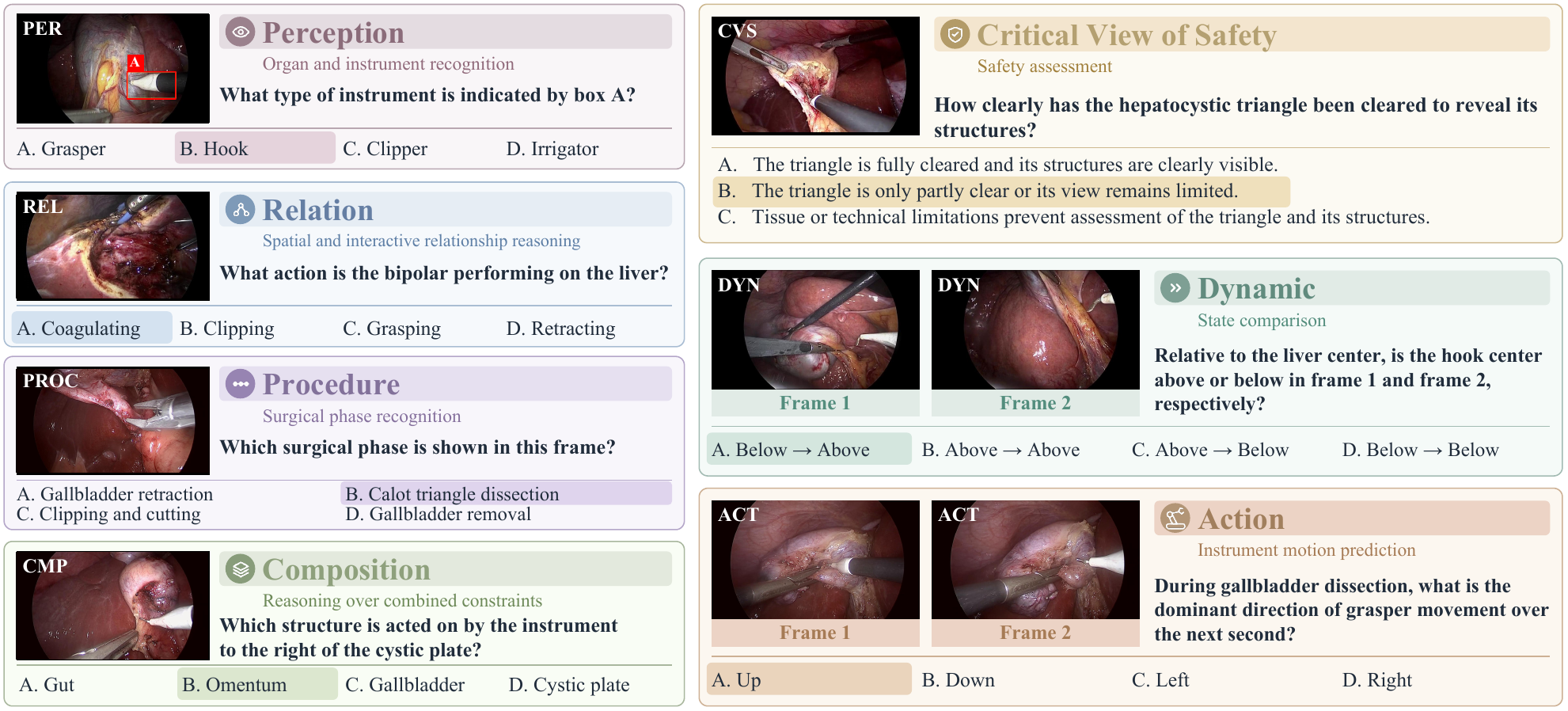}
    \caption{
\textbf{Representative examples from SSGraph-Bench.}
We show multiple-choice visual questions across seven task families in laparoscopic cholecystectomy.
The benchmark covers foundational scene understanding, including entity recognition and localization, relation reasoning, and surgical phase recognition.
It further assesses compositional reasoning and surgical safety, and extends to comparing scene states across observed frames and predicting future instrument motion.
}
    \label{fig:benchmark}
\end{figure*}

The attention reward and final reward are
\begin{equation}
\begin{aligned}
&R_{\mathrm{attn},i}
= \frac{g_i}{|\mathcal{A}_{\mathrm{R}}^*|}
  \sum_{\hat e\in\mathcal{M}_i}
  \min\!\left(
  \frac{a_{i,\hat e}^{\mathrm{R}}}{\tau_{\mathrm{R}}},\,1
  \right), \\[3pt]
&R_i
= R_{\mathrm{graph},i}
+ \rho\,\sigma_{\mathrm{graph}}
  \bigl(R_{\mathrm{attn},i}-\bar R_{\mathrm{attn}}\bigr).
\end{aligned}
\label{eq:SSGraph-R1_total_reward}
\end{equation}

We set $R_{\mathrm{attn},i}=0$ when $\mathcal{A}_{\mathrm{R}}^*$ is empty.
Here, $\sigma_{\mathrm{graph}}$ is the population standard deviation of graph rewards within the complete candidate group, and $\bar R_{\mathrm{attn}}$ is the mean attention reward over all $K$ candidates, including zeros.
When all graph rewards are equal, this contribution vanishes, preventing attention from becoming the sole reward signal.
\section{Experiments}
\subsection{SSGraph-Bench Benchmark}
\label{sec:SSGraph-Bench}


As structured intermediate representations, SSGraphs enhance visual and spatial understanding. 
They also provide structured information for downstream tasks, such as procedural reasoning, safety assessment, and action planning.
We introduce \textbf{SSGraph-Bench}, a benchmark for evaluating surgical scene understanding and reasoning in laparoscopic cholecystectomy.
It organizes evaluation into seven complementary capabilities: (1) \emph{Perception}, (2) \emph{Relation}, (3) \emph{Procedure}, (4) \emph{Composition}, (5) \emph{Critical View of Safety}, (6) \emph{Dynamic}, and (7) \emph{Action}. 
These evaluations also provide a unified platform linking representation quality, scene understanding, and even action planning.

\begin{itemize}
    \item \textbf{Perception:} measures the ability to recognize surgical instruments and determine their presence and location in an image.

    \item \textbf{Relation:} assesses whether models understand how instruments interact with anatomical structures and how surgical entities are spatially related.

    \item \textbf{Procedure:} evaluates whether models can connect visual evidence to the surgical workflow and identify the current surgical phase.

    \item \textbf{Composition:} tests whether models can integrate multiple interaction and spatial relations to reason under combined constraints.

    \item \textbf{Critical View of Safety:} assesses whether models can interpret visual evidence for the three CVS criteria and judge whether CVS is achieved.

    \item \textbf{Dynamic:} measures the ability to compare two observed frames and distinguish stable states from changes in the surgical scene.

    \item \textbf{Action:} evaluates whether models can use two observed frames and surgical phase information to predict the future movement direction of a specified instrument.
\end{itemize}


\begin{table*}[t!]
\centering
\caption{
\textbf{Evaluation on SSGraph-Bench.}
We compare SSGraph-R1 with 20 baselines across three categories: closed-source, open-weight, and surgical-domain models.
Results are multiple-choice VQA accuracies (\%; higher is better).
Average denotes the unweighted mean across the seven task families.
The \textcolor[HTML]{081D58}{\textbf{best}},
\textcolor[HTML]{2171B5}{\textbf{second-best}}, and
\textcolor[HTML]{6BAED6}{\textbf{third-best}}
scores in each performance column are highlighted.
SSGraph-R1 ranks among the top three in most of the seven task families
and achieves overall performance comparable to leading closed-source models.
}
\label{tab:scenebench-main-without-overall}
\vspace{4pt}
\begingroup
\definecolor{SBTopOneColor}{HTML}{081D58}
\definecolor{SBTopTwoColor}{HTML}{2171B5}
\definecolor{SBTopThreeColor}{HTML}{6BAED6}
\newcommand{\SBTopOne}[1]{\textcolor{SBTopOneColor}{\textbf{#1}}}
\newcommand{\SBTopTwo}[1]{\textcolor{SBTopTwoColor}{\textbf{#1}}}
\newcommand{\SBTopThree}[1]{\textcolor{SBTopThreeColor}{\textbf{#1}}}
\small
\setlength{\tabcolsep}{0.75pt}
\renewcommand{\arraystretch}{1.04}
\begin{tabular*}{\linewidth}{@{}l@{\hspace{3pt}\extracolsep{\fill}}l c *{8}{c}@{}}
\toprule
\multirow{2}{*}{\textbf{Type}} & \multirow{2}{*}{\textbf{Models}} & \multirow{2}{*}{\textbf{Params}} & \multicolumn{8}{c}{\textbf{SSGraph-Bench}} \\
\cmidrule(l){4-11}
& & & \textbf{Percep.} & \textbf{Rel.} & \textbf{Comp.} & \textbf{Proc.} & \textbf{CVS} & \textbf{Dyn.} & \textbf{Act.} & \textbf{Average} \\
\midrule
\multirow{5}{*}{\shortstack[l]{\textbf{Closed}\\\textbf{Source}}} & Claude Opus 5.5 & \textemdash & \SBTopTwo{85.56} & \SBTopTwo{78.06} & \SBTopOne{70.00} & 76.67 & \SBTopTwo{48.15} & \SBTopOne{66.67} & \SBTopTwo{69.00} & \SBTopOne{70.59} \\
 & Claude Sonnet 5.5 & \textemdash & 79.44 & 72.78 & 63.06 & 70.00 & 42.33 & \SBTopThree{54.33} & 61.00 & 63.28 \\
 & GPT-6 Sol & \textemdash & 63.33 & 57.50 & 46.11 & 51.67 & 33.33 & 39.67 & 46.00 & 48.23 \\
 & GPT-6 Astra & \textemdash & 66.11 & 65.00 & 55.28 & 71.67 & \SBTopThree{46.56} & 51.33 & 56.00 & 58.85 \\
 & Gemini 3.1 Pro Preview & \textemdash & \SBTopOne{86.67} & \SBTopThree{77.78} & \SBTopTwo{69.72} & 73.33 & \SBTopOne{51.85} & \SBTopTwo{60.67} & \SBTopThree{67.00} & \SBTopThree{69.57} \\
\midrule%
\multirow{10}{*}{\shortstack[l]{\textbf{Open}\\\textbf{Weights}}} & DeepSeek V4 Flash Vision Exp & \textemdash & 69.44 & 69.17 & 49.72 & 66.67 & 37.57 & 43.67 & 52.00 & 55.46 \\
 & GLM 5.3 Flash & 320B & 77.78 & 77.22 & 54.17 & 66.67 & 39.68 & 50.67 & 58.00 & 60.60 \\
 & Kimi K3 & 2.8T & \SBTopThree{81.11} & 75.83 & 54.44 & \SBTopTwo{80.00} & 39.68 & 49.00 & 57.00 & 62.44 \\
\cmidrule(l){2-11}
 & InternVL3.5-8B-HF & 8B & 62.78 & 57.78 & 38.61 & 51.67 & 17.99 & 34.67 & 41.00 & 43.50 \\
 & LLaVA-OneVision-2-8B-Instruct & 8B & 74.44 & 62.50 & 45.56 & 58.33 & 22.75 & 42.33 & 48.00 & 50.56 \\
 & Qwen3-VL-8B-Instruct & 8B & 67.78 & 66.67 & 41.39 & 73.33 & 31.75 & 38.00 & 47.00 & 52.27 \\
 & Qwen3-VL-32B-Instruct & 32B & 63.33 & 67.50 & 48.61 & 70.00 & 37.04 & 46.67 & 52.00 & 55.02 \\
 & Qwen3.5-9B & 9B & 62.22 & 65.00 & 41.39 & 45.00 & 34.92 & 38.33 & 46.00 & 47.55 \\
 & Qwen3.5-27B  & 27B & 66.11 & 68.89 & 45.56 & 50.00 & 41.27 & 47.00 & 52.00 & 52.98 \\
 & Qwen3.8-27B  & 27B & 68.33 & 70.83 & 48.06 & 51.67 & 42.86 & 48.33 & 54.00 & 54.87 \\
\midrule%
\multirow{5}{*}{\shortstack[l]{\textbf{Domain}\\\textbf{Specific}}} & NVIDIA Surg-CholecT50 & 7B & 80.00 & 68.89 & 54.17 & \SBTopThree{78.33} & 21.69 & 44.00 & 52.00 & 57.01 \\
 & EndoChat & 13B & 57.22 & 56.94 & 38.89 & 41.67 & 35.98 & 24.33 & 37.00 & 41.72 \\
 & SurgLLaVA-Video & 3.63B & 28.89 & 28.61 & 33.06 & 23.33 & 36.51 & 27.00 & 29.00 & 29.49 \\
 & SurgCLIP-$\beta$ & 0.23B & 42.22 & 28.33 & 27.78 & 43.33 & 38.10 & 32.67 & 33.00 & 35.06 \\
 & PeskaVLP & \textemdash & 35.56 & 29.44 & 31.39 & 33.33 & 36.51 & 30.00 & 31.00 & 32.46 \\
\midrule%
& \textbf{Ours} & 8B & \SBTopTwo{85.56} & \SBTopOne{84.44} & \SBTopThree{63.61} & \SBTopOne{85.00} & \SBTopTwo{48.15} & 51.67 & \SBTopOne{73.00} & \SBTopTwo{70.20} \\
\bottomrule
\end{tabular*}
\par\vspace{3pt}
\endgroup
\end{table*}

SSGraph-Bench, shown in Figure~\ref{fig:benchmark}, is a multiple-choice VQA benchmark comprising 1,549 questions across 26 task types and seven task families. 
It uses 1,770 distinct input frames from nine laparoscopic cholecystectomy videos in CholecT45. All nine test videos are strictly excluded from SSGraph-R1 training and validation. 
We integrate action annotations from CholecT45~\cite{nwoye2022rendezvous}, phase and instrument-presence labels from Cholec80~\cite{twinanda2017endonet}, object and spatial annotations from SSG-VQA~\cite{yuan2024advancing}, movement-direction labels annotated by domain experts, and safety scores from Cholec80-CVS~\cite{rios2023cholec80cvs}. 
Annotation alignment, consistency checks, and expert visual review support label reliability, offering the most comprehensive assessment of surgical scene understanding in laparoscopic cholecystectomy.

\subsection{Evaluation on SSGraph-Bench}

We compare the performance of our SSGraph-R1 with other models on SSGraph-Bench across seven task families: Perception (Percep.), Relation (Rel.), Composition (Comp.), Procedure (Proc.), Critical View of Safety (CVS), Dynamic (Dyn.), and Action (Act.). 
The results are shown in Table~\ref{tab:scenebench-main-without-overall}.



\textbf{Baselines.}
We compare against three groups of baselines. 
Closed-source models include Claude Opus 5.5, Claude Sonnet 5.5, GPT-6 Sol, GPT-6 Astra, and Gemini 3.1 Pro Preview. 
Leading open-weight models include DeepSeek V4 Flash Vision Exp, GLM 5.3 Flash, Kimi K3, InternVL3.5-8B-HF, LLaVA-OneVision-2-8B-Instruct, Qwen3-VL-Instruct (8B and 32B), Qwen3.5 (9B and 27B), and Qwen3.8-27B. 
We also evaluate surgical-domain baselines, including NVIDIA Surg-CholecT50~\cite{nvidia_surg_cholect50}, EndoChat~\cite{wang2026endochat}, SurgLLaVA-Video~\cite{li2026surgpub}, SurgCLIP-$\beta$~\cite{perez2026surglavi}, and PeskaVLP~\cite{yuan2024procedure}. 
We report accuracy for each capability category and the macro-average across the seven categories.

\textbf{Overall performance.}
SSGraph-R1 achieves a macro-average accuracy of 70.20\%, outperforming all evaluated open-weight and surgical-domain baselines. 
It also achieves performance comparable to leading closed-source models, including Claude Opus 5.5 and Gemini 3.1 Pro Preview. 
Its family-macro accuracy is within 0.4 percentage points of the strongest baseline, Claude Opus 5.5.

\textbf{Gains over the backbone.}
Compared with Qwen3-VL-8B-Instruct, SSGraph-R1 improves all seven categories and increases average accuracy by 17.93 percentage points. 
These gains extend beyond relation recognition, suggesting that our training approach benefits broader surgical scene understanding. 
It also outperforms Qwen3-VL-32B-Instruct and Qwen3.8-27B by 15.18 and 15.34 points, respectively. 
These results highlight the effectiveness of our training approach at a smaller model scale.

\begin{figure*}[!t]
    \centering
    \includegraphics[width=\linewidth]{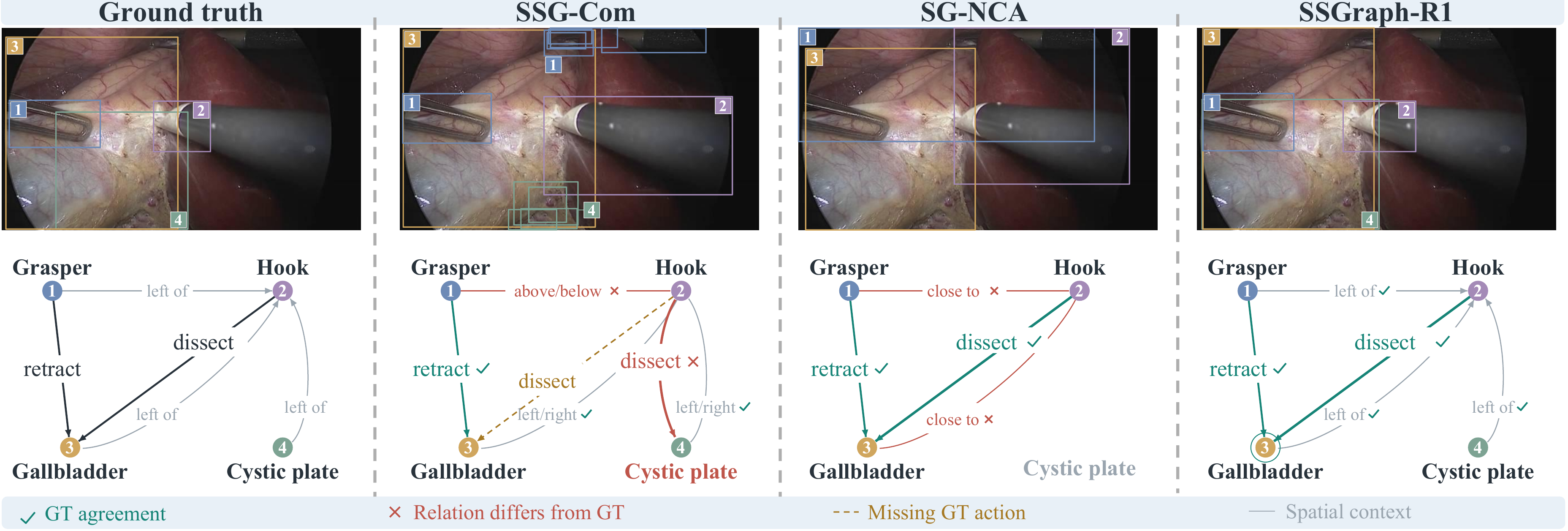}
    \caption{
    \textbf{Qualitative comparison of surgical scene graph generation.}
We compare SSG-Com, SG-NCA, and SSGraph-R1 against the ground truth
on the same surgical frame.
    }
    \label{fig:graph_comp}
\end{figure*}

\textbf{Performance across capabilities.}
SSGraph-R1 ranks among the top three models in most task families and achieves the highest accuracy in Relation, Procedure, and Action. 
Notably, it matches Claude Opus 5.5 in Perception (85.56\%) while outperforming it in all three categories. 
This profile suggests a particular strength in interpreting interactions and their procedural context beyond identifying scene entities. 
Together, these findings support the value of graph-centered learning for connecting entity-level perception with broader surgical reasoning.

\subsection{Scene Graph Generation Performance and Ablation Analysis}

We evaluate the quality of generated surgical scene graphs, the contribution of each training component, and the utility of these graphs for downstream scene understanding.

\textbf{Evaluation metrics.}
We use 2,173 frames, excluding VID66 to avoid overlap with SSG-Com's validation data.
All methods are evaluated using the same reference annotations and evaluation code within each comparison.
We follow the scene graph detection (SGDET) setting~\cite{xu2017scenegraph, tang2020unbiased}, which requires predicting object boxes, categories, and relations without ground-truth boxes.
A recovered triplet must match the subject, predicate, and object labels, with an IoU of at least 0.5 for both endpoint boxes.
We report image-averaged Recall (R) and category-averaged mean Recall (mR), without top-$K$ truncation.
We also report object detection AP@50 and Failure Rate (FR), the percentage of outputs that cannot be parsed into the required graph format.

\textbf{Comparison with surgical scene graph methods.}
We compare against locally reproduced SSG-Com~\cite{shin2025holisticsurgicalscenegraph} and SG-NCA~\cite{lemke2026sterilizable}.
\textbf{SSG-Com: } learns surgical scene graphs by jointly modeling spatial relations, surgical actions, and operating-hand identity.
\textbf{SG-NCA: } is a lightweight surgical scene graph generation method. It combines neural cellular automata for object segmentation and feature extraction with a lightweight relation predictor.


\begin{table}[t]
\centering
\caption{\textbf{Comparison of surgical scene graph generation quality.}
We compare SSGraph-R1 with SG-NCA and SSG-Com under the SGDET setting.
SSGraph-R1 achieves the highest scores across all reported metrics.}
\label{tab:sgdet_comparison}
\footnotesize
\setlength{\tabcolsep}{2pt}
\renewcommand{\arraystretch}{1.10}
\begin{tabularx}{\columnwidth}{@{}>{\raggedright\arraybackslash}Xcccc@{}}
\toprule
Method & AP@50 $\uparrow$ & Precision $\uparrow$ & Recall $\uparrow$ & mRecall $\uparrow$ \\
\midrule
SG-NCA & 4.86 & 11.34 & 1.42 & 3.09 \\
SSG-Com & 16.16 & 1.75 & 10.51 & 7.21 \\
SSGraph-R1 (ours) & \textbf{35.86} & \textbf{48.26} & \textbf{48.64} & \textbf{35.42} \\
\bottomrule
\end{tabularx}
\end{table}

As shown in Table~\ref{tab:sgdet_comparison}, SSGraph-R1 achieves 35.86\% AP@50, 48.26\% relation Precision, 48.64\% Recall, and 35.42\% mRecall, outperforming both baselines across all four metrics.
The improvements extend beyond relation coverage to relation precision and entity localization.

\textbf{Qualitative comparison.}
Figure~\ref{fig:graph_comp} compares entity localization, action targets, and spatial relations.
SSGraph-R1 achieves close agreement with the annotated regions, with all four displayed entities matched at IoU$\geq$0.5.
SSG-Com shows substantially poorer alignment for the hook and cystic plate, and assigns dissection to the cystic plate rather than the annotated gallbladder.
Our model correctly associates both retraction and dissection with the gallbladder while localizing the corresponding instruments.
SG-NCA also recovers both action triplets, but its boxes derived from merged class masks overlap poorly with the annotated instrument regions.
This example illustrates how SSGraph-R1 combines accurate action--target associations, closer alignment of relation endpoints with GT, and explicit spatial relation within a unified surgical scene graph.

\textbf{Ablation study.}
Table~\ref{tab:surgscene-sgg-ablation} evaluates graph quality and downstream performance of SFT and graph-centered RL.














\begin{table}[t]
\centering
\caption{\textbf{Ablation study.}
FM denotes family-macro accuracy on SSGraph-Bench.}
\label{tab:surgscene-sgg-ablation}
\footnotesize
\setlength{\tabcolsep}{2pt}
\renewcommand{\arraystretch}{1.10}
\begin{tabularx}{\columnwidth}{@{}>{\raggedright\arraybackslash}Xccccc@{}}
\toprule
Model / variant & Precision $\uparrow$ & Recall $\uparrow$ & mRecall $\uparrow$ & F1$\uparrow$ & FM$\uparrow$ \\
\midrule
SFT reference & 24.95 & 29.66 & 12.89 & 27.08 & 59.00 \\
\quad + feature recovery & 34.18 & 36.82 & 18.26 & 35.41 & 62.78 \\
\quad + attention guidance & 31.09 & 34.16 & 16.74 & 32.52 & 61.68 \\
SSGraph-R1 w/o RL & 41.80 & 41.73 & 23.58 & 41.73 & 65.31 \\
SFT + graph-reward GRPO & 36.41 & 39.28 & 28.16 & 37.75 & 63.24 \\
\midrule
w/o attention reward & 44.94 & 44.12 & 33.84 & 44.48 & 67.45 \\
w/o quality gate & 41.04 & 43.21 & 31.46 & 42.05 & 66.58 \\
+ unmatched-rel penalty & \textbf{54.00} & 42.93 & 33.75 & 47.84 & 69.80 \\
\textbf{SSGraph-R1} & 48.26 & \textbf{48.64} & \textbf{35.42} & \textbf{48.45} & \textbf{70.20} \\
\bottomrule
\end{tabularx}
\end{table}


Starting from standard SFT, feature recovery and attention guidance individually improve relation F1 from 27.08\% to 35.41\% and 32.52\%, respectively.
Combining both objectives yields 41.73\% F1 and increases downstream Family Macro from 59.00\% to 65.31\%.
Applying graph-reward GRPO to standard SFT yields 37.75\% F1 and 63.24\% Family Macro.

Relative to visually guided SFT, the full model improves both Precision (41.80\% to 48.26\%) and Recall (41.73\% to 48.64\%), achieving 48.45\% F1 and 70.20\% Family Macro.
Removing the attention reward reduces F1 and Family Macro to 44.48\% and 67.45\%, while removing the quality gate yields 42.05\% and 66.58\%.
These results support the contributions of visual guidance and quality-gated graph-level optimization.

An additional unmatched-relation penalty increases Precision to 54.00\% but reduces Recall to 42.93\%, yielding 47.84\% F1 and 69.80\% Family Macro.
This variant illustrates a precision--coverage trade-off; the full model has the highest observed F1 and downstream accuracy.

\textbf{Graph quality and downstream utility.}
We compare different graph inputs using the same base Qwen3-VL-8B model on SSGraph-Bench (Table~\ref{tab:graph-input-comparison}).
Task Macro and Family Macro denote the unweighted mean accuracy across task types and task families, respectively.
To assess representation quality, we compare graph variants constructed from ground-truth annotations.
SSGraphs outperform action triplets and dense graphs by 12.03 and 3.19 percentage points in Family Macro, respectively.
Even generated SSGraphs exceed ground-truth-derived dense graphs by 2.02 points.
These results support SSGraph as an effective intermediate representation that combines actions with relevant spatial context.
Generation quality also affects downstream performance. 
Our generated SSGraphs increase Family Macro from 52.27\% to 70.20\% and Task Macro from 49.99\% to 67.34\%.
In comparison, SSG-Com graphs yield 51.36\% Family Macro and provide no improvement over the no-graph baseline.
With the SSGraph representation fixed, ground-truth graphs further improve Family Macro to 71.37\% and Task Macro to 68.57\%.

\begin{table}[t]
    \centering
    \footnotesize
    \setlength{\tabcolsep}{4pt}
    \renewcommand{\arraystretch}{1.08}
    \caption{Effect of graph representation on downstream accuracy
    with Qwen3-VL-8B (\%).}
    \label{tab:graph-input-comparison}
    \begin{tabular*}{\linewidth}{@{}l@{\extracolsep{\fill}}cc@{}}
        \toprule
        Graph input & Task Macro $\uparrow$ & Family Macro $\uparrow$ \\
        \midrule
        No graph                      & 49.99 & 52.27 \\
        GT SSGraph                    & \textbf{68.57} & \textbf{71.37} \\
        GT action triplets            & 56.90 & 59.34 \\
        GT-derived dense graph        & 64.48 & 68.18 \\
        SSG-Com generated graph        & 49.72 & 51.36 \\
        Generated SSGraph \textbf{(Ours)}       & 67.34 & 70.20 \\
        \bottomrule
    \end{tabular*}
\end{table}

\subsection{Sensitivity to Action-Region Masking}

\textbf{Experimental setup.}
We evaluate nine-way action selection on questions from CholecT45 frames.
Each frame's ROI mask is the union of rectangles enclosing all annotated instrument--target pairs.
Full uses the original image, ROI-only retains the masked regions, and Background retains their complement. Removed pixels are replaced with black.
Generative models receive the queried object names and boxes, while contrastive models rank candidate action descriptions.
We report micro-averaged accuracy in Table~\ref{tab:roi_evidence}.

\begin{table}[t]
\centering
\caption{
\textbf{Action prediction under ROI masking (\%).}
We evaluate models using full images (Full),
interaction regions only (ROI-only),
and images with these regions masked out (Background).
}
\label{tab:roi_evidence}

\begingroup
\definecolor{ROIIncrease}{HTML}{2E7D32}
\definecolor{ROIDecrease}{HTML}{C0392B}
\newcommand{\ROIup}[1]{%
    \,{\scriptsize\textcolor{ROIIncrease}{($\uparrow$#1)}}%
}
\newcommand{\ROIdown}[1]{%
    \,{\scriptsize\textcolor{ROIDecrease}{($\downarrow$#1)}}%
}

\small
\setlength{\tabcolsep}{2pt}
\renewcommand{\arraystretch}{1.08}

\begin{tabular*}{\linewidth}{@{}l@{\extracolsep{\fill}}ccc@{}}
\toprule
Model & Full$\uparrow$ & ROI-only$\uparrow$ & Background$\uparrow$ \\
\midrule
EndoChat
    & 30.69 & 30.92\ROIup{0.23} & 20.29\ROIdown{10.40} \\
SurgCLIP-$\beta$
    & 12.33 & 14.22\ROIup{1.89} & 10.08\ROIdown{2.25} \\
SurgPub
    & 11.55 & 12.33\ROIup{0.78} & 12.33\ROIup{0.78} \\
\shortstack[l]{NVIDIA-Surg}
    & 43.95 & 46.07\ROIup{2.12} & 43.58\ROIdown{0.37} \\
SSGraph-R1\textbf{ (ours)}
    & 54.90 & 56.37\ROIup{1.47} & 11.69\textbf{\ROIdown{43.21}} \\
\bottomrule
\end{tabular*}

\endgroup
\end{table}

\textbf{Information retained in action regions.}
ROI-only inputs yield higher reported scores than Full images across all five models.
SSGraph-R1 achieves similar observed accuracy with Full and ROI-only inputs: 54.90\% and 56.37\%, respectively.

\textbf{Dependence on local visual evidence.}
Several baselines retain similar accuracy after the annotated action regions are removed.
This weak response suggests that their predictions are insufficiently constrained by the visual evidence of the current interaction.
Their performance may instead be sustained by contextual cues or learned associations, limiting what prediction accuracy alone reveals about visual understanding.
SSGraph-R1 preserves its performance when action evidence is retained, but degrades markedly when those regions of evidence are removed.
\section{Conclusion}
We present SSGraph, an instrument-centered scene graph representation for structured surgical understanding.
Building on this representation, we develop SSGraph-R1, an 8B vision--language model that combines visually grounded supervision with graph-centered reinforcement learning.
The generated graphs provide structured context that improves downstream performance across seven task families.
Experiments further demonstrate gains in graph quality and the model's reliance on interaction-relevant visual evidence.
These findings show that our method generates scene graphs that more faithfully reflect the current image, providing richer structured context for downstream surgical tasks.






{
    \small
    \bibliographystyle{IEEEtran}
    \bibliography{main}
}


\end{document}